# Effects of Positional Descriptors on Data-Driven Time-Series Prediction of Strut Axial Force during Staged Excavation

Jihoon Kim and Heejung Youn[*]

Department of Civil and Environmental Engineering, Hongik University, Seoul 04066, Republic of Korea

* Corresponding author. E-mail address: geotech@hongik.ac.kr

## Abstract

This study investigates the role of strut positional information in data-driven time-series prediction of axial forces during staged excavation. An encoder-only Transformer was trained on simulated axial-force responses, either alone or supplemented with different positional descriptors: installation depth, relative installation depth, and installation order. A numerical database comprising 6,300 finite element analyses covering diverse excavation and support conditions was used for model training and evaluation. Compared with a baseline model trained on the axial-force response alone ($R^2 = 0.797$), the models incorporating installation depth and relative installation depth yielded the largest improvements in predictive accuracy, with $R^2$ increasing to 0.839 and 0.836, respectively, while installation order yielded a smaller improvement ($R^2 = 0.813$). Permutation feature importance analysis confirmed that the models actually relied on these descriptors, rather than simply benefiting form having an extra input. A pairwise similarity analysis further showed that struts at similar positions tend to show similar axial-force response patterns, offering a plausible explanation for these improvements. The improvement became more pronounced at longer prediction horizons and was consistently observed across different time-series prediction architectures. When the numerically trained models were applied to field measurements without additional training or fine-tuning, incorporating installation depth likewise improved $R^2$ from 0.822 to 0.888. These results demonstrate that positional information provides complementary predictive value for improving strut axial-force prediction.

## 1. Introduction

Deep excavations supported by retaining walls and strut systems are constructed in a staged manner, during which stress redistribution within the soil–structure system evolves progressively as excavation proceeds. As a result, the axial force of each strut does not develop independently at each excavation stage but is strongly influenced by its loading history [1-3]. The prediction of strut axial forces is therefore inherently a time-series forecasting problem, in which previously developed axial force sequences provide essential information for predicting future responses. Reliable prediction of strut axial forces is of great importance, as it can be effectively utilized as a key basis for timely assessment of structural stability and load conditions at construction sites.

Traditionally, excavation-induced structural responses have been evaluated using empirical design methods, simplified analytical formulations, and numerical simulations such as the finite element method (FEM). Among these approaches, FEM-based inverse analysis calibrated using field monitoring data is often regarded as one of the most reliable techniques for reproducing observed excavation behavior [4, 5]. However, inverse analysis is computationally demanding and time-consuming, requiring repeated numerical simulations and iterative optimization procedures, which limits its applicability for continuous or near-real-time prediction during construction [6, 7]. Moreover, the inverse problem is inherently ill-posed, such that multiple combinations of soil parameters may reproduce similar measured responses [8]. As a result, the calibrated parameters are not necessarily unique and may not always represent physically realistic ground conditions, thereby restricting their practical use for predictive purposes during ongoing excavation.

To address these limitations, machine learning (ML) and deep learning (DL) approaches have been increasingly adopted in geotechnical engineering to predict excavation-induced responses. Numerous studies have demonstrated that data-driven models can learn complex nonlinear relationships directly from monitoring data without relying on empirical formulations or computationally intensive inverse analysis procedures [9–12]. In particular, time-series learning models such as Recurrent Neural Networks (RNN) and Long Short-Term Memory (LSTM) networks have been applied to predict retaining wall deformation and ground settlement during excavation [13–17]. These studies indicate that deep learning-based models can provide practically useful predictions directly from numerical analyses and monitoring data, highlighting their potential for excavation monitoring and on-site decision-making [18]. Compared with deformation-based response prediction, however, relatively few studies have focused on the data-driven prediction of internal forces in excavation support systems, particularly strut axial forces.

Existing studies on strut axial force prediction also remain limited in scope. In many cases, prediction models rely on a broad set of input variables, including soil parameters or design constants, to improve performance. From a practical standpoint, reliance on such parameters may limit practical applicability because their actual values are inherently uncertain [19] and cannot be precisely characterized throughout the excavation site. Consequently, prediction models relying on these parameters may depend on estimated or representative values that do not fully reflect the actual field conditions. Furthermore, most existing studies focus primarily on demonstrating prediction feasibility rather than systematically investigating how input feature design influences prediction performance.

Among the potential input features, strut positional information is particularly attractive because it is explicitly defined during construction and can be obtained without relying on uncertain ground parameters. Previous numerical and field studies have consistently reported that strut axial forces exhibit different temporal evolution patterns depending on their installation depth and sequence. Upper-level struts typically experience rapid force mobilization during early excavation stages, followed by partial unloading as excavation progresses, whereas lower-level struts often show delayed but more pronounced increases in axial force at later stages [20-22]. These position-dependent behaviors, observed repeatedly in both finite element analyses and field monitoring data, suggest that the time-series patterns of strut axial forces are inherently dependent on strut position [23-25].

Despite this physical understanding, how strut position should be represented in data-driven time-series prediction remains unclear. Positional descriptors such as absolute depth, relative position with respect to retaining wall geometry, and installation sequence encode different aspects of the excavation system and may therefore contribute differently to prediction. A systematic comparison of these representations is thus needed to identify how positional information can be effectively utilized for strut axial-force prediction.

Accordingly, this study investigates the contribution of positional information to data-driven time-series prediction of strut axial forces during staged excavation. An encoder-only Transformer was adopted as the primary prediction framework, in which simulated axial-force responses were used together with different positional descriptors. Multiple models were constructed under identical data and training conditions to systematically compare the predictive contribution of installation depth, relative installation depth, and installation order, with a random descriptor included as a non-informative reference. The contribution of each descriptor was further examined through permutation feature importance analysis and evaluated across different prediction horizons. In addition, cross-architecture evaluation was conducted to determine whether the observed effects were specific to the Transformer architecture, and the applicability of positional information was further examined using field measurements. Through these analyses, this study aims to provide a systematic understanding of how positional information contributes to strut axial-force prediction and to establish its effectiveness across different prediction conditions.

# 2. Methodology

## 2.1. Base Model Architecture

### 2.1.1. Encoder-only Transformer

In this study, an encoder-only Transformer was employed as the base architecture to predict future strut axial forces from historical axial-force sequences [26]. The encoder-only Transformer is a neural network architecture that models contextual dependencies within an input sequence through self-attention mechanisms without relying on a decoder structure. Its self-attention mechanism enables the model to capture dependencies among axial-force observations at different time steps [27].

The model input is first projected into a dimensional embedding space, $d_{\text{model}}$. Let the embedded input sequence be represented as

$$X \in \mathbb{R}^{L \times d_{\text{model}}}$$

where $L$ denotes the sequence length and $d_{\text{model}}$ is the embedding dimension. Since the self-attention mechanism does not inherently account for the sequential order of the input, sinusoidal positional encoding $PE$ is incorporated into the input embeddings. Consistent with the implemented architecture, the input embeddings are scaled by $\sqrt{d_{\text{model}}}$ before the positional encoding is added. The resulting input representation to the Transformer encoder is defined as

$$H^{(0)} = \sqrt{d_{\text{model}}}\, X + PE$$

The sinusoidal positional encoding for position $pos$and dimension $i$ is defined as

$$PE_{(p,os\ 2i)} = \sin\left(\frac{pos}{10000^{2i/d_{\text{model}}}}\right)$$

$$PE_{(p,os\ 2i+1)} = \cos\left(\frac{pos}{10000^{2i/d_{\text{model}}}}\right)$$

Each encoder layer consists of a multi-head self-attention (MHSA) module followed by a position-wise feed-forward network (FFN), with residual connections and layer normalization. For the first encoder layer, the input representation $H^{(0)}$ is linearly projected into queries, keys, and values as

$$Q = H^{(0)}W^Q,\ K = H^{(0)}W^K,\ V = H^{(0)}W^V$$

where $W^Q$, $W^K$, and $W^V$ are learnable projection matrices. The scaled dot-product attention is then computed as

$$\text{Attention}(Q, K, V) = \text{softmax}\left(\frac{QK^T}{\sqrt{d_k}}\right)V$$

where $d_k$ denotes the dimension of the key vectors. In MHSA, this operation is performed in parallel across multiple attention heads, and their outputs are concatenated and linearly transformed to capture dependencies across different representation subspaces. The resulting representations are subsequently processed by a position-wise FFN defined as

$$\text{FFN}(x) = \text{ReLU}(xW_1 + b_1)\,W_2 + b_2$$

where $\text{ReLU}$ denotes the activation function used in the Transformer encoder.

Based on this encoder structure, the prediction model was configured to transform the input axial-force responses into a fixed-dimensional representation and subsequently map this representation to future axial forces. In this study, the input was projected into a 64-dimensional embedding space, followed by layer normalization and sinusoidal positional encoding. The specific construction of the model input, including the incorporation of strut positional descriptors, is described in Section 2.1.2. The embedded sequence was then processed through three encoder layers with eight attention heads, a feed-forward dimension of 128, and a dropout rate of 0.1. Padded positions were excluded from the attention operation using a padding mask.

To convert the sequence-level output of the Transformer encoder into the final prediction, the representations corresponding to valid sequence positions after the final encoder layer were aggregated through mean pooling. This operation produced a fixed-dimensional representation summarizing the historical axial-force responses. The pooled representation was then passed through a prediction head consisting of layer normalization, a fully connected layer with GELU activation and dropout, and a final linear layer that simultaneously outputs the predicted axial forces over the predefined prediction horizon.

### 2.1.2. Strut positional descriptor

A positional descriptor describes where a strut is located within the excavation system. Although axial-force time-series data capture the temporal evolution of the strut response, they do not explicitly represent the spatial context associated with that response. To provide this information to the prediction model, positional information was represented as an additional scalar descriptor assigned to each axial-force sequence. Three physically interpretable representations were considered: installation depth, relative installation depth, and installation order. Installation depth represents the absolute vertical position of the strut, while relative installation depth represents its position normalized by the retaining-wall length to account for geometric differences among excavation conditions. Installation order represents the sequential position at which the strut is installed during staged excavation. Thus, the three descriptors provide different representations of the spatial and construction-related context of each strut.

To systematically evaluate these representations, all models (models A–E) were independently trained and evaluated using the Transformer backbone described in Section 2.1.1, as summarized in Table 1. Model A was defined as the baseline and used only the axial-force response without any positional descriptor. Models B, C, and D incorporated installation depth, relative installation depth, and installation order, respectively. Model E used a randomly generated scalar descriptor as a non-informative reference to examine whether any performance improvement resulted from meaningful positional information rather than simply from the addition of an auxiliary input.

For models B–E, the scalar descriptor $p$ was incorporated into the input sequence through an embedding and concatenation procedure. First, the descriptor was transformed into a 16-dimensional representation through a linear layer followed by a GELU activation:

$$e_p = \mathrm{GELU}\left(W_p p + b_p\right),\ e_p \in \mathbb{R}^{16},$$

where $e_p$ denotes the embedded positional descriptor. Because a single descriptor value characterizes each strut and remains constant throughout the input axial-force sequence, the resulting embedding was repeated across all time steps. At each sequence position, this 16-dimensional descriptor embedding was then concatenated with the corresponding scalar axial-force observation:

$$z_t = \begin{bmatrix} x_t \\ e_p \end{bmatrix} \in \mathbb{R}^{17},$$

where $x_t$ denotes the axial-force observation at the $t^{\mathrm{th}}$ time step. The concatenated input was subsequently projected into the 64-dimensional Transformer embedding space:

$$h_t = W_{\mathrm{in}} z_t + b_{\mathrm{in}},\ h_t \in \mathbb{R}^{64}.$$

The resulting sequence of embeddings was then processed through the Transformer encoder described in Section 2.1.1. In contrast, model A directly projected the scalar axial-force observation $x_t$ into the 64-dimensional embedding space without descriptor concatenation.

Accordingly, all models shared the same Transformer backbone and prediction architecture and were trained and evaluated under the same conditions. They differed only in whether an auxiliary descriptor was provided and, for models B–E, in the information represented by that descriptor. This controlled configuration enabled the contribution of strut positional information and the relative effectiveness of different positional representations to be evaluated independently.

**Table 1. Definition and representation of positional descriptors for models A-E**

| Model | Positional descriptor | Physical meaning | Representation |
| ---: | ---: | ---: | ---: |
| **A** | None (Baseline) | No positional information | - |
| **B** | Installation depth | Absolute vertical position | $z$ |
| **C** | Relative installation depth | Position relative to retaining-wall geometry | $z/H_w$ |
| **D** | Installation order | Sequential order of strut installation | $n$ |
| **E** | Random | Non-informative control descriptor | $r \sim U(0,1)$ |

## 2.2. Data Generation

### 2.2.1. Numerical models with diverse excavation scenarios

Two-dimensional finite element models were constructed using PLAXIS-2D to generate strut axial-force time-series data under various excavation and support configurations. As shown in Fig. 1(a), the numerical domain was 100 m in width and 50 m in depth and consisted of 5 horizontal soil layers with thicknesses of 4, 6, 8, 12, and 20 m from the ground surface, respectively. The overall domain and stratigraphic configuration were maintained consistently throughout the numerical analyses, while the excavation and support configurations were systematically varied. Fig. 1(b) illustrates a representative excavation scenario, characterized by a final excavation depth ($H_e$) of 17.5 m, retaining-wall length ($H_w$) of 23.0 m, initial strut installation depth ($z_0$) of 3.0 m, and vertical strut installation interval ($z_{\text{interval}}$) of 2.5 m.

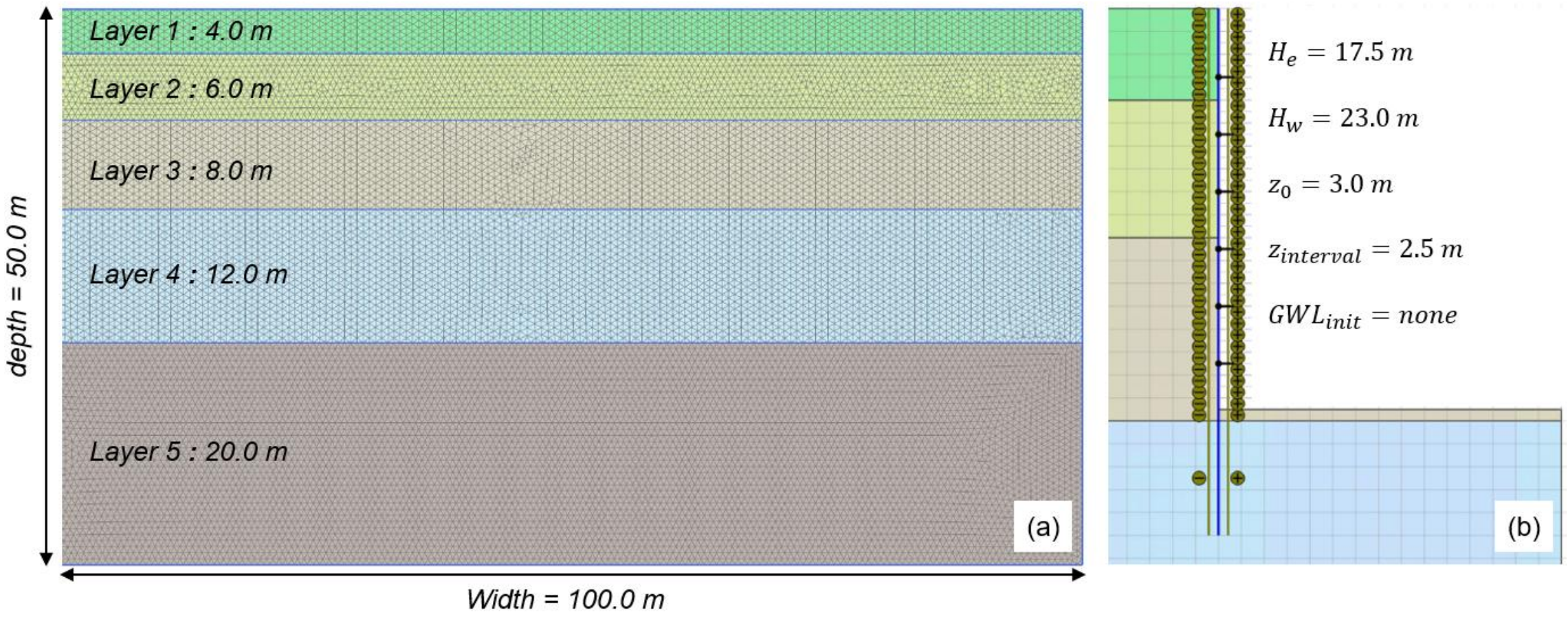

**Fig. 1. Numerical model: (a) soil stratification and (b) representative excavation scenario: $H_e$ = 17.5 m, $H_w$ = 23.0 m, $z_0$ = 3.0 m, $z_{interval}$ = 2.5 m and no groundwater**

The excavation process was simulated incrementally at 0.5 m depth intervals. Each strut was activated after the excavation had advanced 0.5 m below its designated installation depth, representing the sequential installation of struts during excavation. The axial force of each strut was then recorded at every 0.5 m excavation step, thereby generating axial-force time series corresponding to the staged excavation process. Fig. 2 presents a representative numerical result, illustrating the sequential activation and subsequent axial-force development of individual struts according to their installation depths.

The numerical model configurations used to construct the diverse excavation scenarios are summarized in Table 2. Seven excavation conditions were defined by varying the final excavation depth and its corresponding retaining-wall length. In addition, three conditions of initial strut installation depth and three conditions of vertical strut installation interval were considered. Combining these conditions resulted in $7 \times 3 \times 3 = 63$ distinct excavation scenarios. The groundwater condition for each numerical run was randomly selected from four predefined conditions: no groundwater, or an initial groundwater level at depths of 5, 10, or 15 m below the ground surface. For scenarios with groundwater, the groundwater level on the excavation side was progressively lowered to the excavation level as excavation proceeded. Because the groundwater condition was randomly assigned for each run, it was not treated as an independent factor in defining the excavation scenarios.

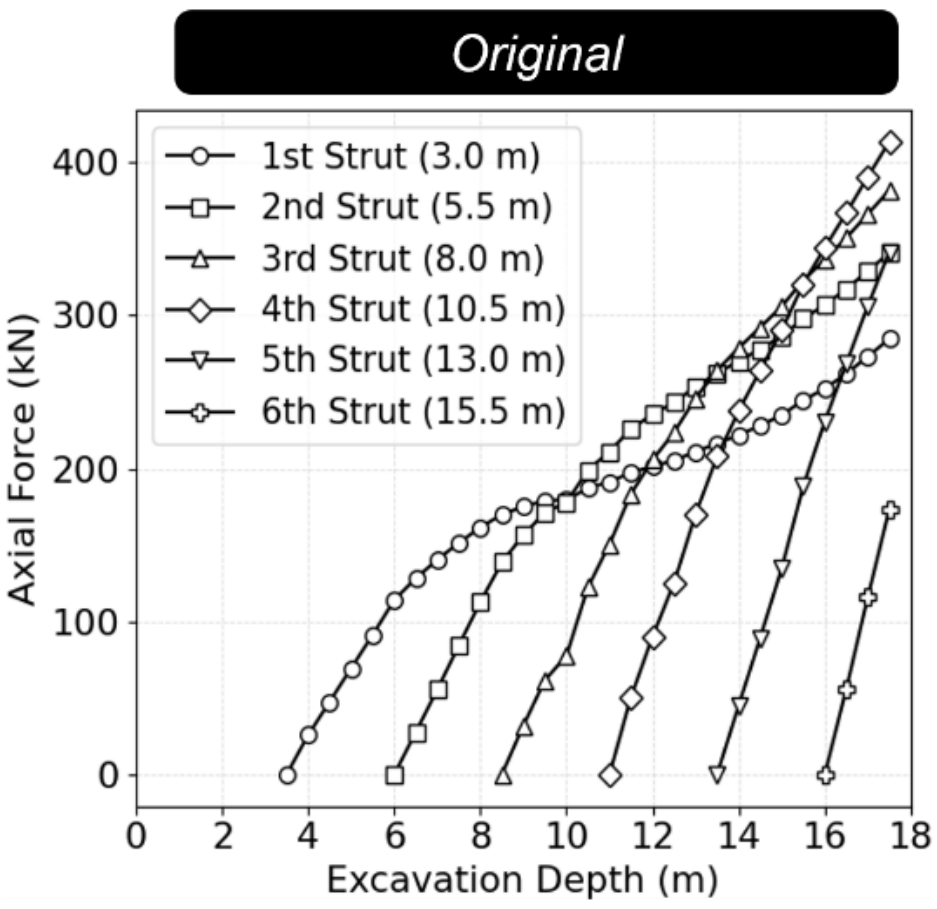

**Fig. 2. Representative strut axial-force responses obtained from numerical analysis**

As also summarized in Table 2, for each of the 63 scenarios, 100 numerical analyses were performed using different parameter sets, resulting in a total of 6,300 numerical analyses. For each run, the material and structural parameters were varied while maintaining the corresponding excavation and support configuration, thereby generating a broad range of ground and structural conditions within each scenario. The geotechnical properties for these repeated analyses were generated using Latin Hypercube Sampling (LHS), while the structural properties were randomly selected from predefined values. Through this scenario-based data generation strategy, axial-force responses were generated for struts installed under diverse excavation geometries and support arrangements, providing a broad range of spatial and sequential strut positions for subsequent model training and evaluation.

**Table 2. Numerical model configurations for scenario generation**

| Category | No. of Conditions | Configuration |
| ---: | ---: | ---: |
| **Excavation depth, $H_e$ (Wall length, $H_w$)** | 7 | 10.0(13.0), 12.5(17.0), 15.0(20.0), 17.5(23.0), 20.0(27.0), 22.5(30.0), 25.0(32.0) m |
| **Initial strut installation depth, $z_0$** | 3 | 1.0, 2.0, 3.0 m |
| **Vertical installation interval, $z_{interval}$** | 3 | 2.0, 2.5, 3.0 m |
| **Initial groundwater level, $GWL_{init}$** | 4 | None, 5.0, 10.0, and 15.0 m (randomly selected) |
| **No. of excavation scenarios** | 63 | $7 \times 3 \times 3$ |
| **Total numerical runs** | 6,300 | 63 scenarios $\times$ 100 runs |

### 2.2.2. Material properties

For the 100 numerical runs performed for each excavation scenario, different sets of geotechnical properties were generated using Latin Hypercube Sampling (LHS) to account for variability in ground conditions. LHS stratifies the prescribed range of each variable into intervals of equal probability, providing balanced coverage of individual parameter ranges with a limited number of samples [28].

The constitutive models and prescribed ranges of the geotechnical properties are summarized in Table 3. The hardening soil (HS) model was adopted for Layers 1–4, whereas the Mohr–Coulomb (MC) model was used for Layer 5. Five geotechnical properties—saturated unit weight ($\gamma_{sat}$), void ratio ($e$), cohesion ($c$), friction angle ($\phi$), and reference secant stiffness ($E_{50}^{ref}$)—were independently sampled within the layer-specific lower and upper bounds given in Table 3. For the HS model, the reference oedometer stiffness ($E_{oed}^{ref}$) and reference unloading/reloading stiffness ($E_{ur}^{ref}$) were determined as $E_{50}^{ref}$ and $3E_{50}^{ref}$, respectively, rather than being independently sampled [29].

With five independently sampled properties for each of the soil layers, the resulting parameter space comprised 25 dimensions. For each excavation scenario, LHS was independently performed over this 25-dimensional space with a sample size of 100, providing one complete set of geotechnical properties for each numerical run. This procedure enabled the prescribed parameter ranges to be systematically covered while generating diverse combinations of ground conditions for each excavation scenario.

In addition to the geotechnical properties, the structural properties were also varied by randomly selecting the retaining-wall flexural rigidity ($EI$) from 100, 200, 400, 600, and 800 $MN \cdot m^2/m$ and the strut axial rigidity ($EA$) from 100, 200, 400, 600, 800, 1,000, and 1,200 MN for each numerical run.

**Table 3. Constitutive models and ranges of geotechnical properties used for LHS**

| Geotechnical properties | Layer 1 (HS model) | Layer 2 (HS model) | Layer 3 (HS model) | Layer 4 (HS model) | Layer 5 (M-C model) |
| ---: | ---: | ---: | ---: | ---: | ---: |
| $\boldsymbol{\gamma_{sat}}$ $\boldsymbol{(kN/m^3)}$ | 15.0 – 25.0 | 15.0 – 25.0 | 15.0 – 25.0 | 18.0 – 28.0 | 20.0 – 28.0 |
| $\boldsymbol{e}$ | 0.3 – 0.7 | 0.3 – 0.7 | 0.3 – 0.7 | 0.3 – 0.7 | 0.001 – 0.1 |
| $\boldsymbol{C}$ $\boldsymbol{(kPa)}$ | 2.0 – 15.0 | 2.0 – 15.0 | 10.0 – 30.0 | 20.0 – 50.0 | 30.0 – 100.0 |
| $\boldsymbol{\varphi}$ $\boldsymbol{(^\circ)}$ | 20.0 – 35.0 | 20.0 – 35.0 | 20.0 – 40.0 | 20.0 – 40.0 | 25.0 – 45.0 |
| $\boldsymbol{E_{50}^{ref}}$ $\boldsymbol{(MPa)}$ | 5.0 – 25.0 | 10.0 – 45.0 | 20.0 – 60.0 | 30.0 – 150.0 | 50.0 – 1,000.0 |
| $\boldsymbol{E_{oed}^{ref}}$ $\boldsymbol{(MPa)}$ | $E_{50}^{ref}$ | $E_{50}^{ref}$ | $E_{50}^{ref}$ | $E_{50}^{ref}$ | - |
| $\boldsymbol{E_{ur}^{ref}}$ $\boldsymbol{(MPa)}$ | $3 * E_{50}^{ref}$ | $3 * E_{50}^{ref}$ | $3 * E_{50}^{ref}$ | $3 * E_{50}^{ref}$ | - |

* HS and MC denote the hardening soil and Mohr-Coulomb models, respectively.

### 2.2.3. Database construction and model training

The numerical analyses generated strut axial-force responses under diverse excavation, support, and material conditions. These results were subsequently processed to construct the database used for model training and evaluation. Simulated responses, however, are inherently smoother and more idealized than field measurements, which may contain fluctuations arising from measurement uncertainty and construction activities. To improve the robustness and generalization capability of the prediction model against such variability, Gaussian-noise-based data augmentation was applied to the simulated data [30]. For each strut response, Gaussian noise was generated relative to its maximum axial force $M$ as

$$\epsilon_t \sim \mathcal{N}(0, (\alpha M)^2),$$

where $\alpha$ denotes the noise-scale parameter controlling the magnitude of the perturbation. To introduce temporally smooth fluctuations rather than independent point-wise noise, the generated noise was smoothed using a moving-average window. The window length was determined as a proportion $r$ of the non-zero sequence length, where $r$ denotes the temporal smoothing ratio. During data augmentation, $\alpha$ and $r$ were randomly selected to generate perturbations with varying magnitudes and temporal characteristics. The smoothed noise was then added to the original axial-force sequence. Zero-force periods prior to strut activation were preserved, while negative axial forces resulting from noise injection were constrained to zero.

The 6,300 numerical results were first divided into training, validation, and test sets at a ratio of 70%, 20%, and 10%, respectively. The partitioning was performed at the numerical-result level and was consistently maintained throughout the subsequent database construction. Gaussian-noise-based augmentation was then applied only to the training subset. Three independently augmented realizations were generated for each training result and added to the original training data, whereas the validation and test sets consisted only of the original numerical results. Fig. 3 illustrates an example of the augmentation applied to the original numerical result shown in Fig. 2. The augmented responses exhibit different local fluctuations while retaining the overall force-development patterns of the original data.

Within each subset, the responses were converted into input–target sequences using a sliding-window approach. The sequences were generated only when at least 5 non-zero axial-force observations were available following strut activation. For each eligible prediction point, up to 50 preceding axial-force observations were used as the input sequence, while the subsequent 15 observations were defined as the prediction target. When more than 50 preceding observations were available, only the most recent 50 were retained. Sequences shorter than 50 steps were padded to a fixed length of 50, with the padded positions excluded from model computation using a padding mask. For models B–E, each sequence was paired with the positional descriptor of the corresponding strut, whereas model A used the axial-force sequence alone. Through this procedure, a total of 652,000 input–target sequences were generated as the final database. The same training, validation, and test partitions were consistently used for models A–E to ensure direct performance comparison under identical data conditions.

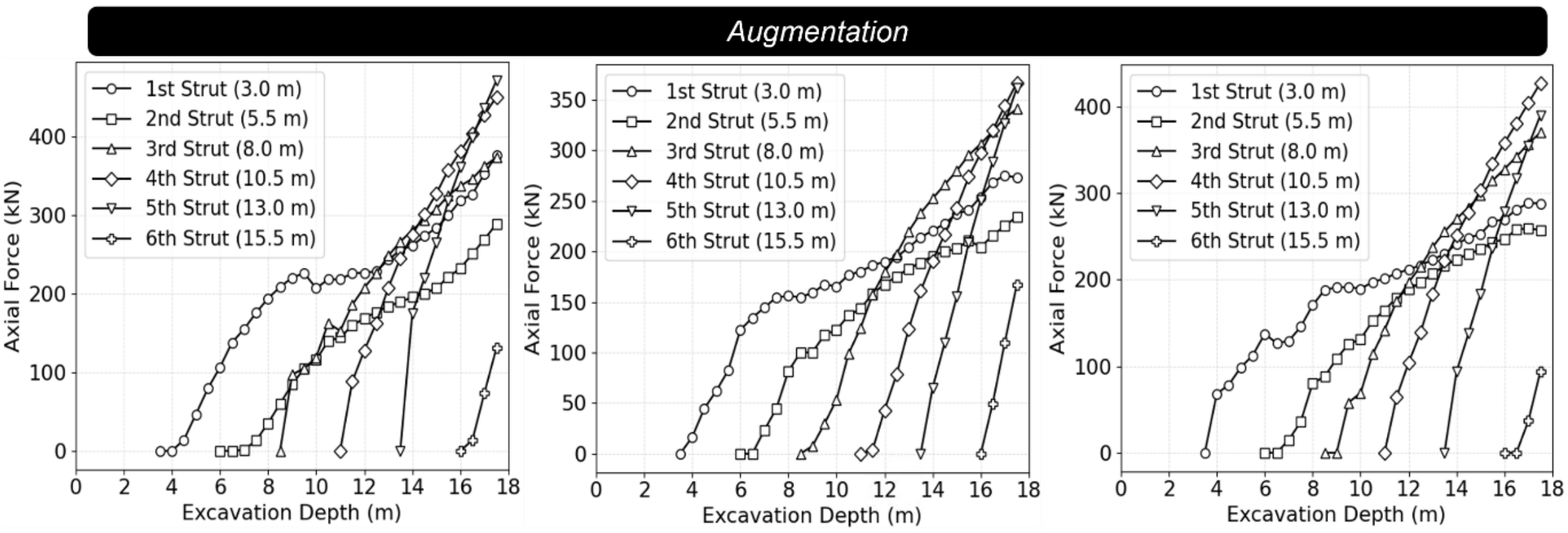

**Fig. 3. Data augmentation via Gaussian noise injection**

Prior to model training, the axial-force values and positional descriptors were scaled as follows. The strut axial-force values were divided by 10,000 considering the maximum axial-force range in the database. Among the positional descriptors, installation depth was divided by 100, while relative installation depth was inherently bounded between 0 and 1. Installation order was also divided by 100.

All models were trained using the mean squared error (MSE) between the predicted and target axial-force sequences as the loss function. The Adam optimizer [31] was employed with a learning rate of 0.001 and a batch size of 512. Each model was trained for 100 epochs, and the model parameters obtained at the final epoch were used for evaluation.

## 2.3. Evaluation Strategy

### 2.3.1. Overall prediction performance evaluation

The prediction accuracy of models A–E was evaluated using four complementary evaluation metrics: the coefficient of determination ($R^2$) [32], mean absolute error (MAE) [33], symmetric mean absolute percentage error (sMAPE) [34], and index of agreement (IoA) [35]. These metrics were used to quantify the overall goodness of fit, absolute prediction error, relative prediction error, and agreement between the predicted and actual axial forces, respectively. The performance metrics were calculated as

$$R^2 = 1 - \frac{\sum_{i=1}^{N}(y_i - \hat{y}_i)^2}{\sum_{i=1}^{N}(y_i - \bar{y})^2}$$

$$MAE = \frac{1}{N}\sum_{i=1}^{N} |y_i - \hat{y}_i|$$

$$sMAPE = \frac{100}{N}\sum_{i=1}^{N} \frac{2|y_i - \hat{y}_i|}{|y_i| + |\hat{y}_i| + \epsilon}$$

$$IoA = 1 - \frac{\sum_{i=1}^{N}(y_i - \hat{y}_i)^2}{\sum_{i=1}^{N}(|\hat{y}_i - \bar{y}| + |y_i - \bar{y}|)^2}$$

where $y_i$ and $\hat{y}_i$ denote the actual and predicted axial forces, respectively; $\bar{y}$ is the mean of the actual values; $N$ is the total number of evaluated prediction points; and $\epsilon = 10^{-8}$ is a small constant introduced to avoid division by zero in the sMAPE calculation. Higher $R^2$ and IoA values indicate better predictive performance, whereas lower MAE and sMAPE values indicate smaller prediction errors.

For each model, all predicted and actual axial-force values over the entire test dataset and prediction horizon were aggregated, and the performance metrics were calculated using the resulting set of prediction points rather than evaluating individual prediction sequences separately. This provided an overall assessment of prediction performance across different excavation scenarios, strut positions, and prediction points. In addition to the quantitative metrics, the predicted axial forces were compared with the corresponding actual values to examine their overall correspondence and identify potential systematic deviations. The same test dataset and evaluation procedure were consistently applied to models A–E, allowing the effects of different positional descriptors on prediction accuracy to be directly compared. To account for variability arising from the stochastic training process, each model configuration was independently trained and evaluated 10 times. For each independent run, the performance metrics were calculated over the entire test dataset and prediction horizon, and the resulting 10 metric values were summarized using their mean and standard deviation.

To further examine whether the contribution of positional information varies with the prediction horizon, models A–E were additionally trained and evaluated using prediction horizons of 5 and 10 steps, in addition to the baseline horizon of 15 steps. Except for the prediction horizon, the model configuration, training procedure, and evaluation conditions were maintained consistently. The performance differences among models A–E were subsequently compared across the three prediction horizons.

### 2.3.2. Permutation feature importance analysis

Permutation feature importance (PFI) analysis was conducted to quantify the contribution of each positional descriptor to the prediction performance [36, 37]. Although the comparison among models A–E identifies the performance improvement associated with the inclusion of positional information, the improvement alone does not directly demonstrate that the model effectively utilizes the relationship between positional information and axial-force response. PFI provides an additional assessment by evaluating the degradation in prediction performance when the association between each positional descriptor and its corresponding axial-force response is intentionally disrupted.

For each descriptor-based model, PFI was performed on the test dataset by randomly permuting the positional descriptor values across samples while leaving the axial-force sequences and all other inputs unchanged. This permutation preserves the original distribution of the descriptor values while disrupting their correspondence with the associated strut sequences. Consistent with the overall performance evaluation, PFI was conducted for each of the 10 independent training runs of each model configuration. For each run, the change in prediction performance after permutation was calculated relative to the corresponding unpermuted test result. The resulting performance changes were then summarized using their mean across the 10 runs. A larger degradation in prediction performance after permutation indicates that the model relies more strongly on the positional information for axial-force prediction.

### 2.3.3. Cross-architecture evaluation

To examine whether the effect of positional information is dependent on a specific prediction architecture, a cross-architecture evaluation was conducted using four additional time-series prediction models: recurrent neural network (RNN) [38], long short-term memory (LSTM) [39], gated recurrent unit (GRU) [40], and temporal convolutional network (TCN) [41]. Together with the encoder-only Transformer, these models represent different mechanisms for extracting temporal information from sequential data. RNN, LSTM, and GRU model temporal dependencies through recurrent state transitions, whereas TCN captures temporal patterns through one-dimensional convolution with progressively increasing dilation. In contrast, the Transformer models dependencies among different time steps through self-attention. The inclusion of these architectures therefore enables the contribution of positional information to be examined across different temporal modeling mechanisms [42] rather than within the Transformer architecture alone.

A representative positional descriptor was selected based on the comparison among the positional descriptors, and its contribution was subsequently evaluated across the different architectures. For each architecture, two configurations were considered: one using only the axial-force response and the other additionally incorporating the selected positional descriptor. The descriptor was provided as an auxiliary input together with the axial-force response, following the same general input strategy adopted for the encoder-only Transformer model. The difference in prediction performance between the two configurations was then compared across the five architectures to evaluate whether the contribution of positional information was consistently observed regardless of the underlying prediction architecture.

The architectural configurations used in the cross-architecture evaluation are summarized in Table 4. Because differences in model capacity could affect the comparison, the hidden or channel dimensions were adjusted such that the numbers of trainable parameters remained approximately comparable across the architectures. The same training database, data partition, prediction horizons, training conditions, and evaluation procedure were consistently applied to all architectures. These controlled conditions allowed the effect of positional information to be compared across architectures while minimizing differences arising from model size or experimental settings.

**Table 4. Architecture configurations used for cross-architecture evaluation**

| Architecture | No. of layers | Hidden/ Channel dimension | Architecture-specific configuration | Trainable parameters |
| --- | --- | --- | --- | --- |
| **Transformer** | 3 | 64 | 8 attention heads; FFN dimension = 128 | 106,991 |
| **RNN** | 3 | 126 | - | 107,671 |
| **LSTM** | 3 | 64 | - | 106,415 |
| **GRU** | 3 | 74 | - | 105,815 |
| **TCN** | 3 | 74 | Kernel size = 3; dilations = 1, 2, 4 | 107,347 |

### 2.3.4. Application to field measurements

To examine whether the contribution of positional information identified from the numerical evaluation extends to actual excavation conditions, an additional evaluation was conducted using field measurements obtained from an urban deep excavation site in Korea. The excavation site had plan dimensions of approximately 29 × 63 m and employed cast-in-place (CIP) walls as the retaining system. The maximum excavation depth varied from approximately 17 to 23 m across the site, while the initial groundwater level ranged from approximately 10 to 14.5 m below the ground surface. The excavation was supported either by struts or by a combined support system consisting of struts at the upper excavation levels and ground anchors at the lower levels. Strut axial forces were monitored at five locations (L-1 – L-5), covering struts with different installation depths across the excavation site. The overall excavation configuration, major construction conditions, locations of the monitored struts, and their preprocessed axial-force responses are presented in Fig. 4.

Because the field measurements were recorded only at discrete excavation stages, with depth intervals of approximately 2–4 m, spline interpolation was applied to resample the axial-force data at 0.5-m intervals, consistent with the numerical database. The resampled field data were subsequently organized into input–target sequences following the same sequence construction procedure used for the numerical database. This preprocessing ensured consistency in the input structure and excavation-depth resolution between the numerical and field datasets, enabling the trained models to be directly applied to the field measurements.

For the field application, a representative positional descriptor was selected based on the preceding numerical evaluation. Prediction performance was then compared between the baseline model using only the axial-force sequence and the corresponding descriptor-based model. Both models were directly applied to the preprocessed field measurements without additional training or fine-tuning on the field data, and corresponding prediction performance was evaluated using the same performance metrics described in Section 2.3.1. This evaluation examined whether the contribution of positional information observed in the numerical analysis was retained when applied to actual field measurements.

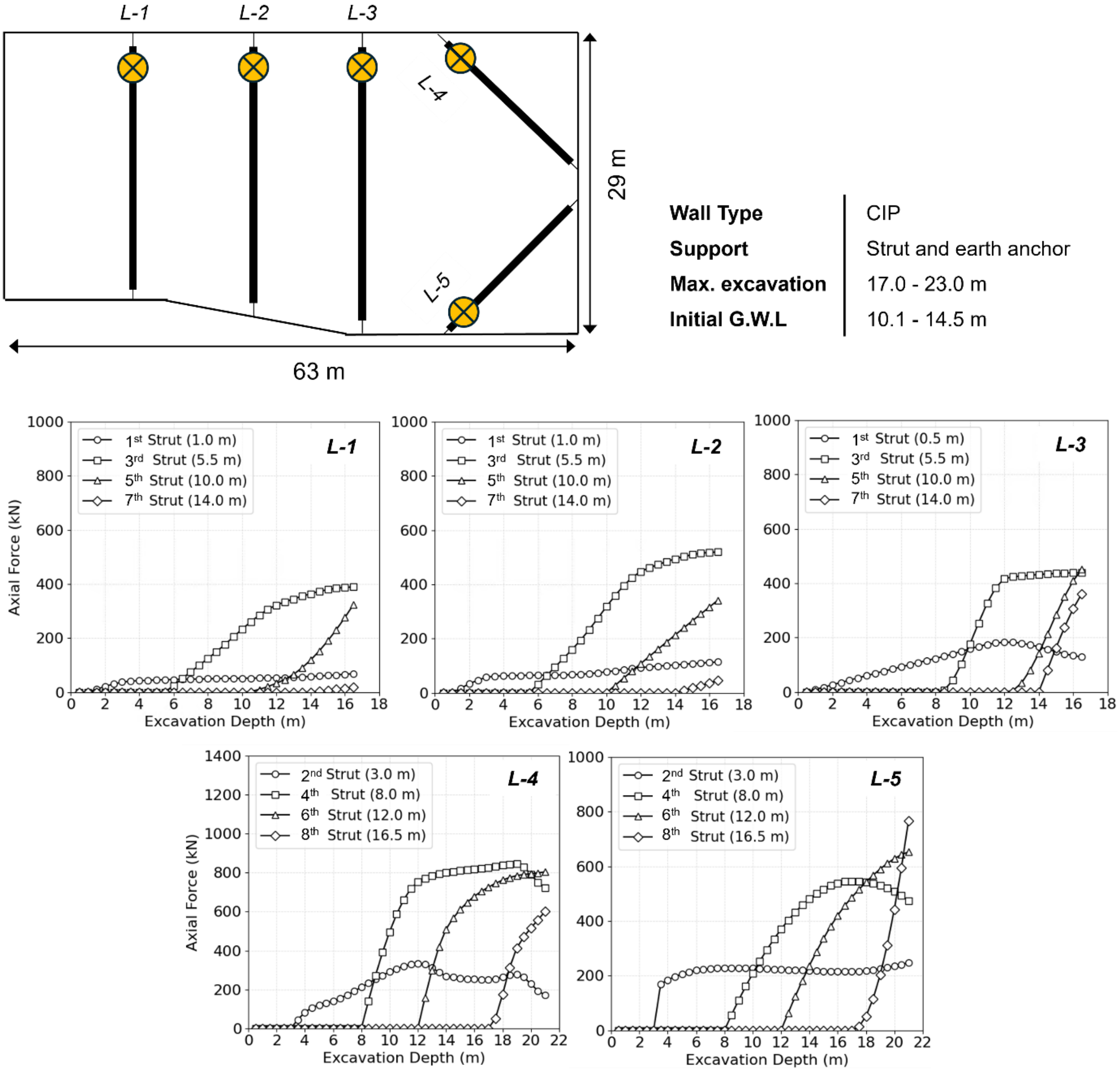

**Fig. 4. Field measurement data used for model evaluation: locations of instrumented struts and measured axial-force responses during excavation**

# 3. Results and Discussion

## 3.1. Overall predictive accuracy comparison

Fig. 5 compares the overall prediction accuracy of models A–E in terms of the coefficient of determination ($R^2$). The baseline model A achieved an average $R^2$ of 0.797. Among the descriptor-based models, models B and C, using installation depth and relative installation depth, respectively, achieved substantially higher $R^2$ values of 0.839 and 0.836. Model D, using installation order, also improved the prediction accuracy to an $R^2$ of 0.813, although the improvement was smaller than those obtained with the depth-based descriptors. These results demonstrate that incorporating physically meaningful positional information improves strut axial-force prediction, while the magnitude of improvement depends on how the positional information is represented.

In contrast, model E, in which a randomly assigned value was provided as an auxiliary descriptor, yielded an $R^2$ of 0.796, which was nearly identical to that of the baseline model A. This result indicates that the improvements observed for models B–D are unlikely to arise merely from the addition of an auxiliary input feature. Rather, the improvements can be attributed to the meaningful positional information represented by the descriptors. In particular, the superior performance of models B and C compared with model D suggests that depth-based descriptors provide more useful predictive information than installation order.

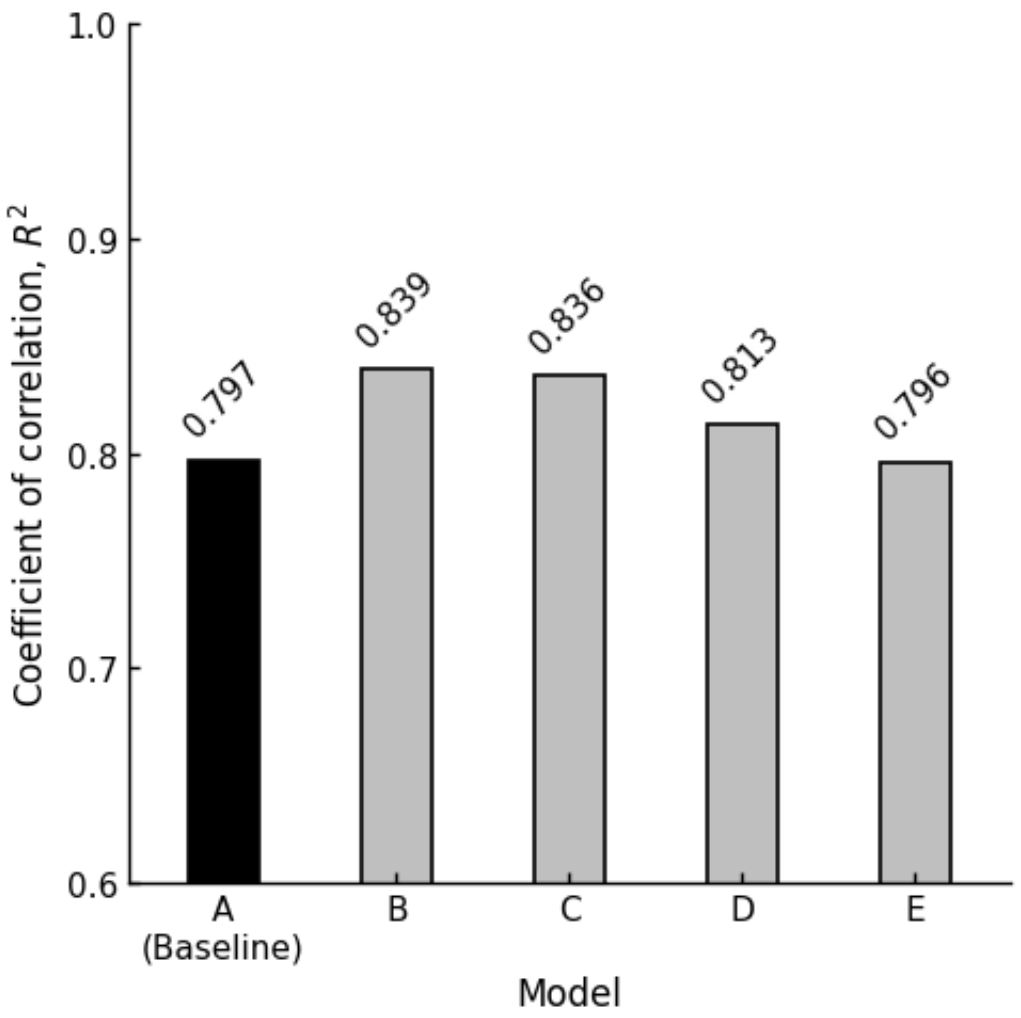

**Fig. 5. Comparison of the mean prediction accuracy of Models A-E in terms of coefficient of determination ($R^2$)**

The detailed prediction performance obtained from the 10 independent training and evaluation runs is summarized in Table 5. The trends observed in $R^2$ were consistently supported by the other evaluation metrics. Model B exhibited the best overall performance, with an IoA of 0.955 and MAE and sMAPE values of 25.078 kN and 13.520%, respectively. Model C showed nearly equivalent performance, with an IoA of 0.954, MAE of 25.373 kN, and sMAPE of 13.639%. Compared with the baseline model A, which yielded an MAE of 28.066 kN and an sMAPE of 14.920%, both depth-based descriptors consistently reduced the absolute and relative prediction errors.

Model D showed an intermediate level of improvement, with an IoA of 0.946, MAE of 25.932 kN, and sMAPE of 14.141%. Although installation order contains information regarding the sequential arrangement of the struts, its smaller improvement compared with models B and C indicates that the form in which positional information is represented influences its effectiveness for axial-force prediction. Model E again exhibited performance comparable to the baseline across all metrics, with an IoA of 0.941, MAE of 27.786 kN, and sMAPE of 14.870%. The consistent trends across $R^2$, IoA, MAE, and sMAPE further support that the observed performance gains are associated with meaningful positional information rather than with a particular evaluation metric. Overall, these results demonstrate that physically meaningful descriptors provide additional predictive information beyond the historical axial-force responses.

**Table 5. Mean prediction performance and standard deviation of models A-E**

| Model | A<br>(Baseline) | B | C | D | E |
| ---: | ---: | ---: | ---: | ---: | ---: |
| **Mean $R^2$** | 0.797 | 0.839 | 0.836 | 0.813 | 0.796 |
| **(SD)** | (± 0.003) | (± 0.002) | (± 0.003) | (± 0.003) | (± 0.002) |
| **Mean IoA** | 0.940 | 0.955 | 0.954 | 0.946 | 0.941 |
| **(SD)** | (± 0.003) | (± 0.001) | (± 0.0004) | (± 0.001) | (± 0.002) |
| **Mean MAE** | 28.066 kN | 25.078 kN | 25.373 kN | 25.932 kN | 27.786 kN |
| **(SD)** | (± 0.395 kN) | (± 0.379 kN) | (± 0.403 kN) | (± 0.437 kN) | (± 0.391 kN) |
| **Mean sMAPE** | 14.920 % | 13.520 % | 13.639 % | 14.141 % | 14.870 % |
| **(SD)** | (± 0.273 %) | (± 0.298 %) | (± 0.268 %) | (± 0.275 %) | (± 0.295 %) |

* SD denotes standard deviation.

## 3.2. Permutation Feature Importance Analysis

The PFI analysis results for models B–E are presented in Fig. 6. Fig. 6(a) compares the mean $R^2$ values obtained across the 10 independent runs before and after permutation of each positional descriptor, while Fig. 6(b) presents the corresponding mean relative changes in $R^2$. A greater performance degradation after permutation indicates a stronger contribution of the corresponding descriptor to the prediction.

The most substantial performance degradation was observed for models B and C. The mean $R^2$ of model B decreased from 0.839 to 0.623 after permutation, while that of model C decreased from 0.836 to 0.624, corresponding to mean relative reductions of 25.7% and 25.4%, respectively. These pronounced reductions indicate that installation depth and relative installation depth provide substantial predictive information and that the prediction performance strongly depends on their correct correspondence with the axial-force responses.

Model D showed a smaller but still distinct reduction, with the mean $R^2$ decreasing from 0.813 to 0.759, corresponding to a mean relative reduction of 6.6%. This indicates that installation order also contributes to the prediction, although its contribution is considerably smaller than those of the depth-based descriptors. This tendency is consistent with the overall prediction accuracy results, where model D showed a smaller improvement than models B and C.

In contrast, model E exhibited virtually no change after permutation, with the mean $R^2$ decreasing only from 0.796 to 0.795, corresponding to a mean relative reduction of 0.1%. The negligible sensitivity to permutation indicates that the random descriptor provides no meaningful predictive information. Overall, the PFI results are consistent with the overall prediction accuracy comparison and provide further evidence that the performance improvements of models B–D are associated with meaningful positional information. In particular, installation depth and relative installation depth exhibited substantially greater contributions than installation order.

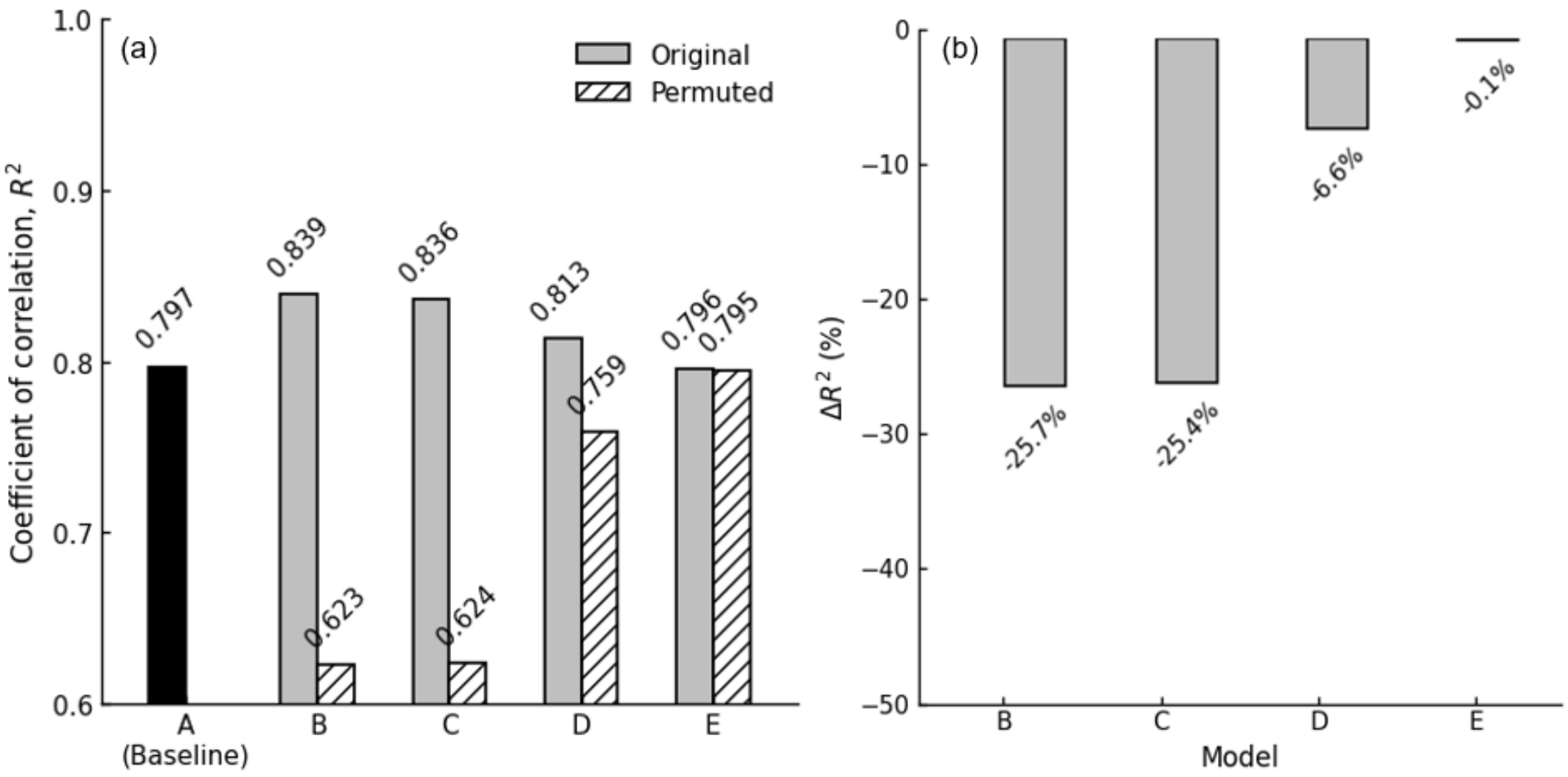

**Fig. 6. PFI analysis results for models B–E: (a) mean $R^2$ before and after permutation and (b) mean relative change in $R^2$.**

### 3.3. Positional Dependence of Axial-Force Response Patterns

The preceding results showed that models B, C, and D, which incorporated positional descriptors, consistently outperformed the baseline model. To further examine the basis of these improvements, an additional analysis was conducted to determine whether the positional descriptors capture systematic variations in axial-force response patterns. If struts with similar positional information exhibit similar response patterns, the descriptors may provide information about response behavior that is not fully represented by the axial-force sequence alone. Accordingly, a pairwise analysis was performed to evaluate the association between positional similarity and axial-force response similarity.

Pearson’s correlation coefficient, $r$, measures the degree of linear association between two sequences [43] and was used to quantify the similarity in axial-force response patterns between each strut pair. For two axial-force sequences $X$ and $Y$, Pearson’s $r$ is calculated as

$$r = \frac{\sum_{i=1}^{n}(x_i - \bar{x})(y_i - \bar{y})}{\sqrt{\sum_{i=1}^{n}(x_i - \bar{x})^2}\sqrt{\sum_{i=1}^{n}(y_i - \bar{y})^2}}$$

where $x_i$ and $y_i$ are the axial forces of two struts at the $i^{\text{th}}$ point, $\bar{x}$ and $\bar{y}$ are their respective mean values, and $n$ is the number of points used for comparison. A value of $r$ approaching 1 indicates strong similarity in temporal response patterns, whereas a lower value indicates weaker similarity. Accordingly, Pearson’s $r$ characterizes similarity in temporal response patterns independently of differences in absolute force magnitude.

To compare only the axial-force responses after each strut became active, only nonzero axial-force values following strut installation were considered. Because struts were installed at different excavation stages, the resulting axial-force sequences had different lengths. To enable consistent pairwise comparison, each sequence was interpolated to 100 equally spaced points using cubic spline interpolation [44]. Pearson’s $r$ was then calculated between the interpolated axial-force sequences for all possible strut pairs in the numerical database.

For each strut pair, the difference in the corresponding positional descriptor was also calculated, and pairs with the same positional difference were grouped. Pearson’s $r$ values within each group were subsequently averaged. Fig. 7 presents the resulting mean Pearson’s $r$ with respect to the differences in (a) installation depth, $\Delta D$, (b) relative installation depth, $\Delta D_r$, and (c) installation order, $\Delta O$, corresponding to the positional descriptors adopted in models B, C, and D, respectively. Accordingly, the horizontal axis represents the positional difference between two struts, while the vertical axis represents the mean similarity of their axial-force response patterns at each positional difference.

As shown in Fig. 7, the mean Pearson’s $r$ generally decreased with increasing positional difference for all three descriptors. Struts with similar installation depths, relative installation depths, or installation orders therefore tended to exhibit more similar axial-force response patterns, whereas greater positional differences were associated with lower response similarity. This consistent tendency demonstrates that axial-force response patterns are systematically related to the positional characteristics represented by these descriptors. The observed relationship suggests that positional descriptors can provide contextual information for distinguishing temporal response patterns associated with different strut positions. This provides a plausible explanation for the improved prediction performance of models B, C, and D observed in the preceding analysis.

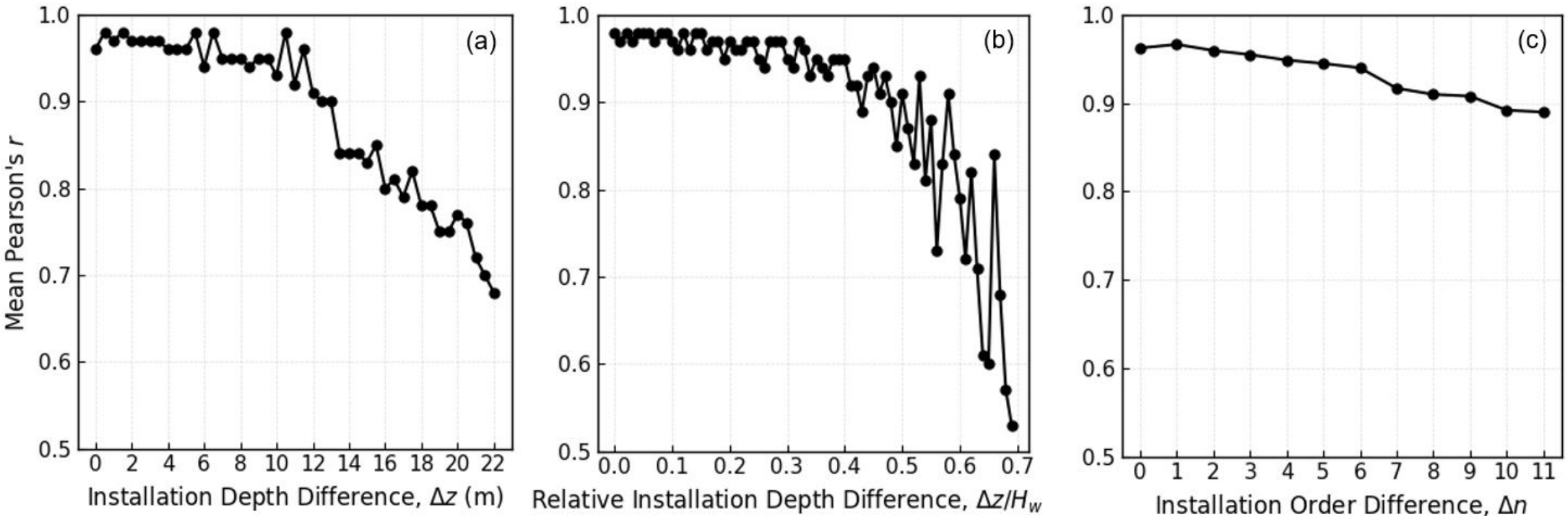

**Fig. 7. Mean axial-force response similarity according to positional difference: (a) installation depth, (b) relative installation depth, and (c) installation order**

## 3.4. Contribution of Positional Descriptors across Prediction Horizons

To investigate how the contribution of positional information varies with the prediction horizon, the prediction horizon was changed from the original 15 steps to 5 and 10 steps, and models A–E were independently trained and evaluated for each prediction horizon. Except for the prediction horizon, the model configuration, training database, data partition, and evaluation procedure were maintained consistently. Fig. 8(a) compares the mean $R^2$ values of models A–E at prediction horizons of 5, 10, and 15 steps. Fig. 8(b) presents the corresponding mean $R^2$ improvements of models B–E relative to the baseline model A at each prediction horizon. The blue line represents the average improvement of models B–D, which incorporate physically meaningful positional descriptors, and was used to illustrate the overall contribution of positional information independently of a specific descriptor.

As shown in Fig. 8(a), the overall prediction accuracy decreased as the prediction horizon increased. At the 5-step horizon, all models achieved similarly high mean $R^2$ values of approximately 0.97, with only minor differences among the models. At the 10-step horizon, the overall $R^2$ values decreased and the performance differences between the baseline and descriptor-based models became more apparent. This separation further increased at the 15-step horizon, where models B and C achieved mean $R^2$ values of 0.839 and 0.836, respectively, compared with 0.797 for the baseline model A.

More importantly, Fig. 8(b) shows that the performance improvement provided by meaningful positional descriptors increased with the prediction horizon. The average $R^2$ improvement of models B–D over the baseline increased from approximately 0.002 at the 5-step horizon to 0.019 and 0.032 at the 10- and 15-step horizons, respectively. Models B and C exhibited the most pronounced horizon-dependent increases, reaching $R^2$ improvements of approximately 0.042 and 0.039 at the 15-step horizon. Model D also consistently improved upon the baseline, although its improvement increased more moderately. In contrast, model E remained nearly identical to, or slightly below, the baseline across all prediction horizons.

These results indicate that the contribution of positional information becomes more pronounced as the prediction horizon increases. For short-term prediction, recent axial-force observations appear to provide sufficient information for predicting the near-future response with high accuracy, thereby limiting the additional benefit of positional information. As the prediction horizon increases, however, recent axial-force observations become less informative for predicting responses further into the future [45]. The absence of a corresponding improvement in model E further indicates that this horizon-dependent gain is associated with meaningful positional information rather than simply with the addition of an auxiliary input feature.

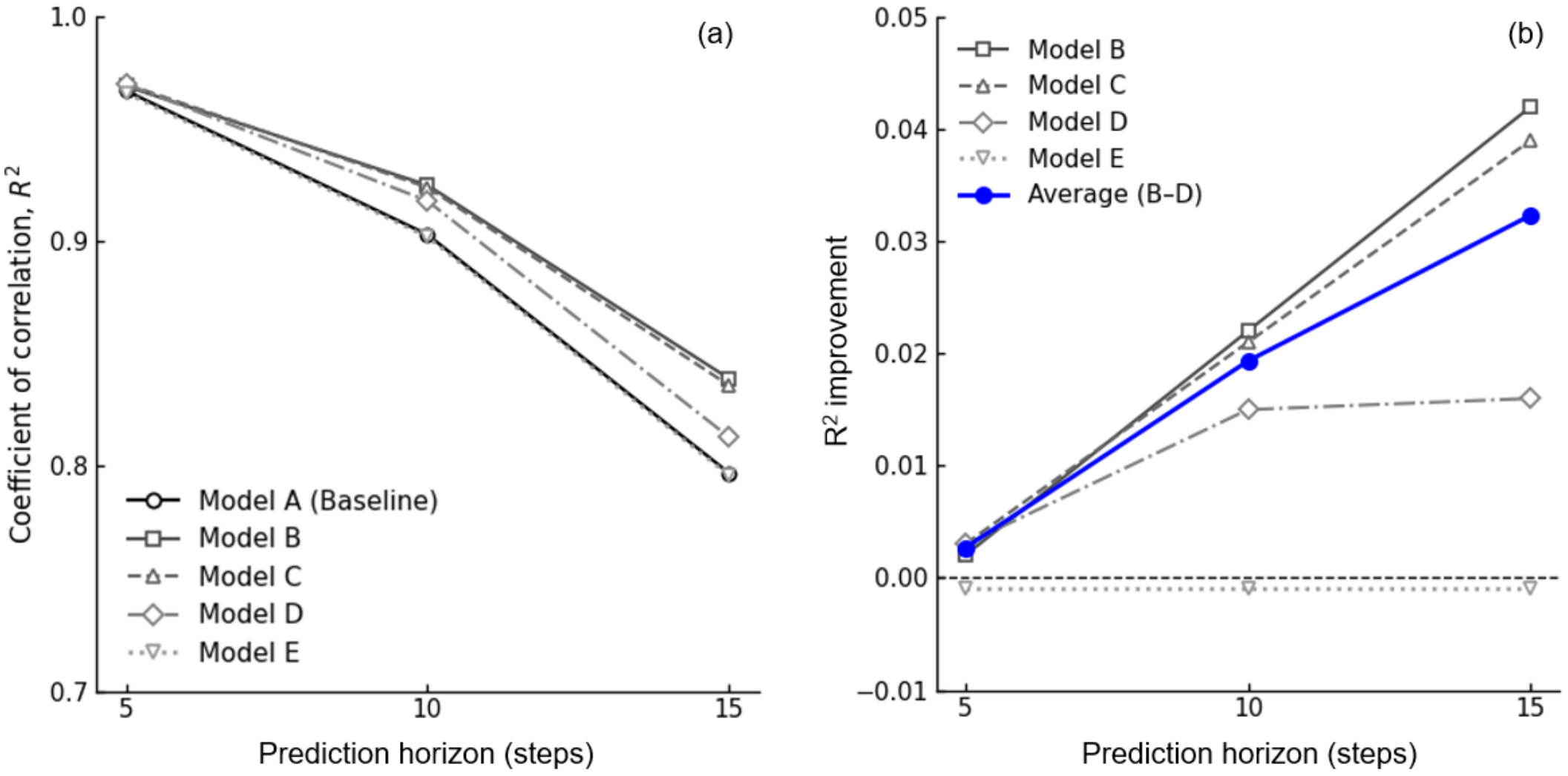

**Fig. 8. Effect of prediction horizon on the contribution of positional information: (a) prediction accuracy and (b) $R^2$ improvement relative to the baseline**

### 3.5. Cross-Architecture Evaluation

To examine whether the contribution of positional information depends on the specific prediction architecture, the effect of installation depth was further evaluated using RNN, LSTM, GRU, and TCN architectures. Installation depth, which achieved the highest mean prediction performance among the evaluated positional descriptors, was selected for the cross-architecture comparison. For each architecture, the prediction performance of the baseline without positional information was compared with that of the corresponding model incorporating installation depth. The number of trainable parameters was maintained at a comparable level across the architectures, as described previously.

Fig. 9(a) compares the mean $R^2$ values obtained with and without installation depth at prediction horizons of 5, 10, and 15 steps. At the 5-step horizon, all architectures achieved similarly high prediction accuracy, and the differences resulting from the inclusion of installation depth were relatively small. As the prediction horizon increased, however, the descriptor-based models consistently outperformed their corresponding baselines. The performance differences became particularly pronounced at the 15-step horizon, with descriptor-based models consistently achieving higher prediction accuracy across the evaluated architectures.

This trend is more clearly illustrated in Fig. 9(b), which presents the mean $R^2$ improvement obtained by incorporating installation depth for each architecture. At the 5-step horizon, the improvements were marginal for all architectures, with an average increase of approximately 0.002 across the five architectures. The average improvement increased to approximately 0.010 at the 10-step horizon and further to approximately 0.034 at the 15-step horizon. At the 15-step horizon, all four additional architectures exhibited positive improvements, ranging from approximately 0.019 for RNN to 0.039 for LSTM, while the encoder-only Transformer showed an improvement of approximately 0.042. Although the magnitude of improvement varied among the architectures, the direction of the effect was consistent.

The consistent improvement across RNN, LSTM, GRU, TCN, and Transformer is particularly notable because these architectures represent different mechanisms for modeling temporal information, including recurrent state transitions, temporal convolution, and self-attention. Despite these architectural differences, the incorporation of installation depth consistently improved prediction performance, with its benefit becoming more pronounced at longer prediction horizons. This consistency suggests that installation depth provides complementary predictive information that is not inherently tied to a particular temporal modeling mechanism. Consequently, the contribution of positional information observed in this study is not specific to the encoder-only Transformer but extends across the different time-series prediction architectures evaluated.

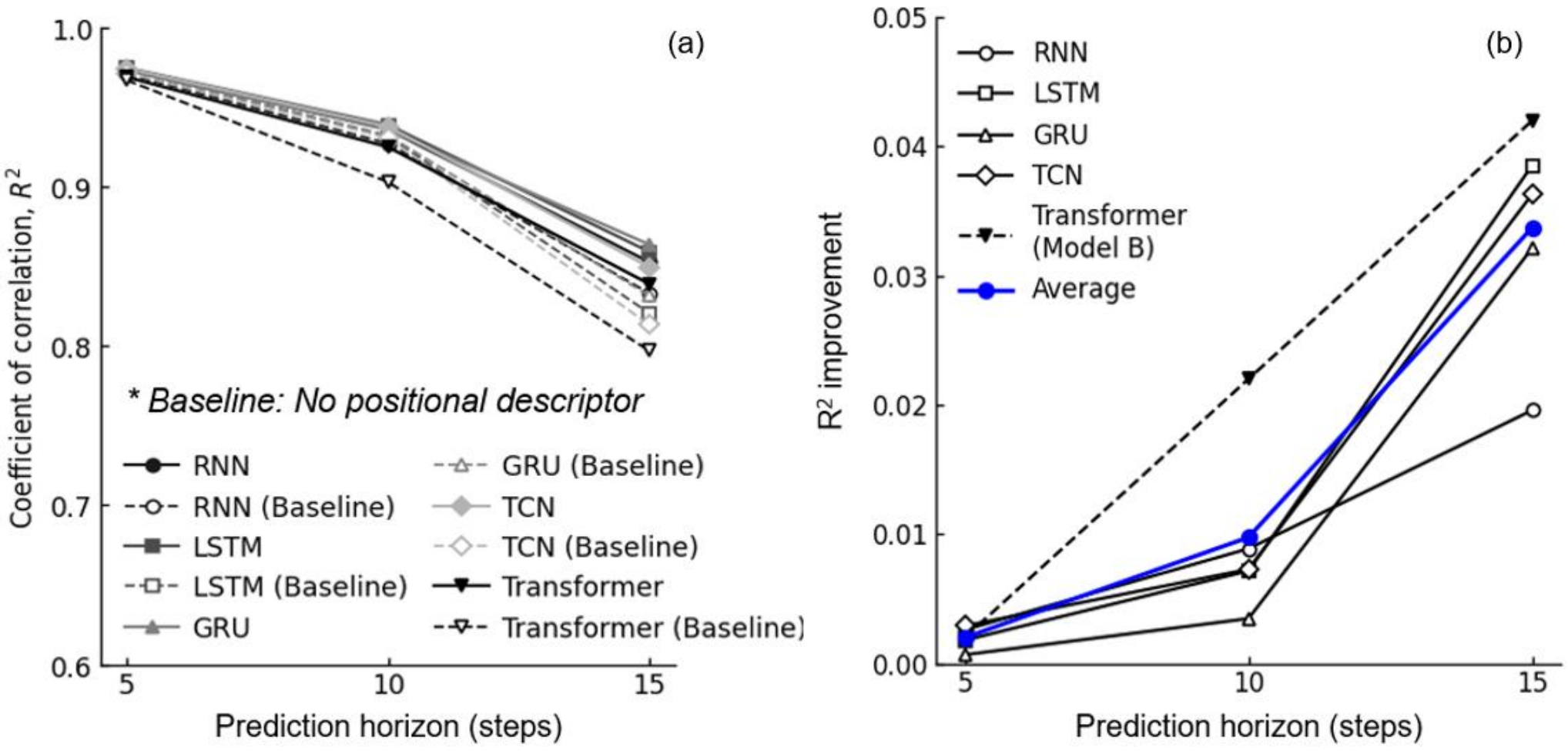

**Fig. 9. Cross-architecture evaluation of representative positional descriptor: (a) mean prediction accuracy and (b) mean $R^2$ improvement across prediction horizons**

## 3.6. Application to Field Measurements

Following the numerical and cross-architecture evaluations, the effect of positional information was further examined using field measurements. The baseline model and model B, representing the descriptor-based approach using installation depth, were applied to the field dataset. Both models were trained exclusively on the numerical database and directly evaluated using the preprocessed field data without any additional training or fine-tuning.

Fig. 10 compares the predicted and measured strut axial forces for the baseline and model B. The baseline achieved an $R^2$ of 0.822, whereas the inclusion of installation depth increased the $R^2$ to 0.888. In addition to the overall improvement in prediction accuracy, a force-dependent prediction bias observed in the baseline predictions was noticeably reduced by incorporating the positional descriptor. The baseline tended to overpredict axial forces in the lower force range, whereas underprediction became more pronounced as the measured axial force increased. In contrast, the predictions of model B were more closely distributed around the line of perfect agreement over a wide range of axial-force levels, indicating a substantial reduction in this force-dependent prediction bias. This result suggests that installation depth provides complementary information that helps account for variations in axial-force response that are not sufficiently represented by the axial-force response alone.

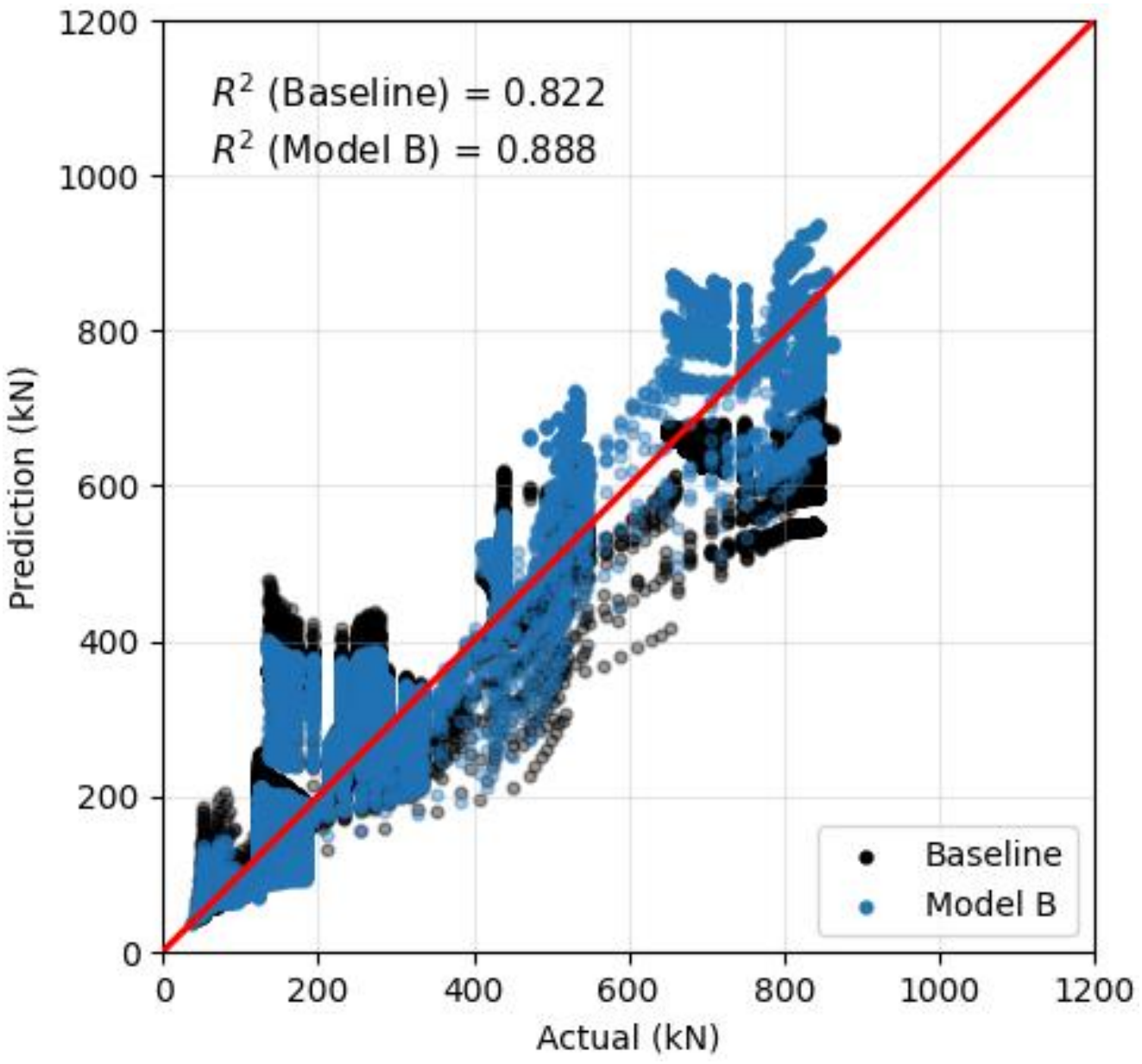

**Fig. 10. Comparison of measured and predicted strut axial forces for the baseline and model B using field measurements**

The detailed prediction performance is summarized in Table 6. Model B consistently outperformed the baseline across all evaluation metrics. In addition to the increase in $R^2$ from 0.822 to 0.888, the IoA increased from 0.942 to 0.972. The MAE decreased by 9.13 kN, from 59.02 to 49.89 kN, while the sMAPE decreased by 2.89 percentage points, from 22.40% to 19.51%. The consistent improvements in both agreement- and error-based metrics confirm that the performance enhancement was not limited to a single evaluation metric.

Despite the differences between the numerical simulations and actual field conditions, model B retained a clear performance advantage over the baseline without using any field measurements for training or fine-tuning. These findings confirm that the predictive contribution of positional information identified through the numerical analyses was also observed in the field measurements.

**Table 6. Prediction performance of the baseline and model B for field measurements**

| Evaluation metric | Model A (Baseline) | Model B (Installation depth) | Change |
| ---: | ---: | ---: | ---: |
| $\mathbf{R^2}$ | 0.822 | 0.888 | +0.066 |
| **MAE (kN)** | 59.02 | 49.89 | -9.130 |
| **sMAPE (%)** | 22.40 | 19.51 | -2.890 |
| **IoA** | 0.942 | 0.972 | +0.030 |

Overall, the results consistently demonstrate the contribution of positional information to strut axial-force prediction from multiple perspectives. The prediction accuracy and PFI analyses confirmed that physically meaningful positional descriptors provide predictive information beyond the axial-force response, while the pairwise response analysis showed that these descriptors are systematically associated with differences in axial-force response patterns. Their contribution became more pronounced at longer prediction horizons and remained consistent across different time-series prediction architectures. Furthermore, the improvement observed in the field measurements indicates that the benefit of positional information was retained when the numerically trained models were directly applied to actual excavation data. Collectively, these findings support the use of positional information as a meaningful source of complementary context for data-driven prediction of strut axial forces during staged excavation.

## 4. Conclusion

This study investigated the contribution of positional information to data-driven time-series prediction of strut axial forces during staged excavation. The effects of different positional descriptors, including installation depth, relative installation depth, and installation order, on prediction performance were systematically evaluated using an encoder-only Transformer and a numerical database constructed from 6,300 excavation analyses. Their predictive contribution was further examined through permutation feature importance analysis, axial-force response similarity, prediction-horizon analysis, cross-architecture evaluation, and field evaluations. The main conclusions are summarized as follows:

- Physically meaningful positional descriptors improved strut axial-force prediction. On average, the three positional descriptors increased the mean $R^2$ from 0.797 to 0.829, whereas the random descriptor provided no improvement.
- Permutation feature importance analysis confirmed that the models effectively utilized positional information. Depth-based descriptors showed substantially greater sensitivity to permutation than installation order, while the random descriptor showed negligible sensitivity.
- Axial-force response patterns were systematically associated with strut position. Smaller positional differences generally corresponded to greater response similarity, providing a plausible explanation for the predictive contribution of positional information.
- The benefit of positional information increased with the prediction horizon and was consistently observed across Transformer, RNN, LSTM, GRU, and TCN architectures, indicating that the effect was not architecture-specific.
- The benefit of incorporating positional descriptors was also observed in the field application results without additional training or fine-tuning, where installation depth increased $R^2$ from 0.822 to 0.888 and improved the other evaluation metrics.

The present study was limited to field measurements from a single excavation site and considered positional information using individual scalar descriptors. Future work should extend the evaluation to multiple excavation sites with diverse conditions and investigate more comprehensive representations of spatial and construction-related information to further assess the generalizability of the proposed approach.

## Data Availability

The data that support the findings of this study are available from the corresponding author, H. Youn, upon reasonable request.

## Disclosure statement

No potential conflict of interest was reported by the authors.

## Acknowledgement

This work was supported by the National Research Foundation of Korea (NRF) grant funded by the Korea government (MSIT) (No. 2023R1A2C1007635).